\documentclass[conference]{IEEEtran}

\usepackage[T1]{fontenc}
\usepackage{newtxtext,newtxmath}

\usepackage{cite}
\usepackage{graphicx}
\usepackage{textcomp}
\usepackage[table]{xcolor}
\usepackage{booktabs}
\usepackage{array}
\usepackage{tikz}
\usetikzlibrary{arrows.meta,positioning,calc}

\definecolor{navy}{RGB}{20,52,99}
\definecolor{slate}{RGB}{71,85,105}
\definecolor{winblue}{RGB}{26,102,168}
\definecolor{losecoral}{RGB}{185,56,52}
\definecolor{amberline}{RGB}{180,108,16}
\definecolor{tealbar}{RGB}{15,118,110}
\definecolor{softblue}{RGB}{238,244,251}
\definecolor{softamber}{RGB}{253,247,235}
\definecolor{softgreen}{RGB}{236,247,241}
\definecolor{softred}{RGB}{252,240,240}
\definecolor{softgray}{RGB}{245,247,250}

\newcolumntype{L}[1]{>{\raggedright\arraybackslash}p{#1}}
\usepackage[hidelinks]{hyperref}

\begin{document}

\title{Right Paper, Wrong Answer: Evidence Use and Computational Intelligence in Scientific Question Answering}

\author{
    \IEEEauthorblockN{
        Vanessander De Matos Muinge\textsuperscript{1},
        Ufuk Tanr{\i}verdi\textsuperscript{2},
        Maula Ahmad Syakur\textsuperscript{2}
    }
    \IEEEauthorblockA{
        \textsuperscript{1}\textit{Dept.\ of Artificial Intelligence and Data Engineering}, Hacettepe University, Ankara, T\"{u}rkiye \\
        \textsuperscript{2}\textit{Dept.\ of Computer Engineering}, Hacettepe University, Ankara, T\"{u}rkiye \\
        \texttt{vdemuinge25@hacettepe.edu.tr}, \texttt{ufuktanriverdi@hacettepe.edu.tr}, \texttt{maulasyakur@hacettepe.edu.tr}
    }
}

\maketitle

\begin{abstract}
Retrieval-augmented systems often find the right scientific paper and still answer wrongly. The IEEE CIS Technical Challenge requires every team to use the same model, Olmo-3.1-32B-Instruct. In our entry, the needed fact was already in the prompt for most wrong answers, so we treated the task as a problem of evidence use, not evidence search. Our submitted system fuses keyword and semantic search, trusts a named paper only when the search results confirm it, keeps passages in page order and uses the challenge's short starter prompt. It scored 64.76 on the public test and reached the top 20 in the final ranking. We also tested computational intelligence (CI) methods on the same problem: fuzzy aggregation, selection by self-certainty and a Choquet integral, a genetic algorithm, and low-rank adaptation (LoRA). None gave a confirmed gain, and each failed on an assumption that we could measure. The council's decider changed its choice when the answers were reordered, confidence rewarded fluent copying of wrong evidence, retrieval had little room to improve, and the adapters copied the form of their training answers. For each method, we report its assumption and how we checked it.
\end{abstract}

\section{Introduction}
Two papers about IFMIF-DONES describe the same test stand for vacuum accidents. The accelerator paper describes a 28~m stand with readings at 20~kHz~\cite{podadera2025}. The safety paper reproduces the last 30~m of the vacuum line with gauges that read at 1~kHz~\cite{torregrosa2025}. Asked to compare them, an earlier version of our system credited the 1~kHz gauges to the accelerator paper, although both passages were in its prompt. In two separate audits, the needed fact was already in the prompt for most wrong answers: 14 of 20 on a 50-question test, and 25 of 34 on 89 DONES questions. \emph{The model had the evidence but did not use it.}

Every team uses the same model, \texttt{allenai/Olmo-3.1-32B-Instruct}~\cite{olmo3} (OLMo), on one H100 GPU, within a 1~GB archive and one hour for 50 hidden questions. The questions cover IFMIF-DONES engineering and AI research papers, and the score is the mean of the two domain accuracies. Most of the model's 64 layers attend only to the last 4,096 tokens, and only every fourth layer sees the whole prompt.

If the evidence is usually already in the prompt, more evidence is unlikely to help. In our tests, it did not help: a context of 24,000 tokens lowered accuracy in both domains ($+1/{-}8$ on AI, $p = 0.039$). We therefore built our system to reduce what can mislead the model (Section~\ref{sec:system}). It uses a gate that trusts a named paper only when the search results confirm it, keeps passages in page order, and uses the short starter prompt of the challenge~\cite{starterkit}. The starter prompt gave our two best public scores. In the terms of the challenge, the system uses dynamic knowledge fusion (two searches merged, and the context shared out for each question) and prompt engineering by the removal of instructions.

Computational intelligence (CI) offers stronger tools: combining several answers, selecting the most certain one, evolving the retrieval settings, or adapting the model weights. We built each and measured the assumption behind it. For example, a decider helps only if the candidate answers disagree often, so we measured how often they disagree. These measurements help explain why no tool gave a confirmed improvement over the simpler system. Our contributions are:
\begin{enumerate}
    \item \textbf{A top-20 system} (64.76 public) that helps a fixed model use the evidence that is already in its prompt.
    \item \textbf{Tests of four CI families}: fuzzy aggregation, selection by uncertainty with a Choquet integral, a genetic algorithm, and LoRA. For each family, we give the assumption behind it and how we checked it (Table~\ref{tab:results}).
    \item \textbf{A testing protocol} that adapts standard paired tests~\cite{derrac2011} to grading by an LLM: measure how often the grader changes its verdict, then the largest gain a method can give.
\end{enumerate}

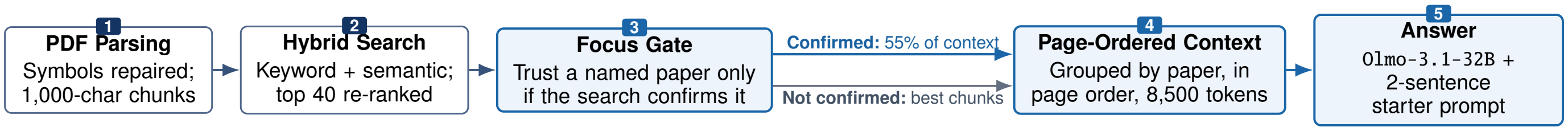
\begin{figure*}[!t]
\centering
\resizebox{\textwidth}{!}{%
\begin{tikzpicture}[
    font=\footnotesize\sffamily,
    >=Latex,
    stepbox/.style={draw=navy!75, rounded corners=2.5pt, fill=white, line width=0.65pt, align=center, inner sep=3.0pt, minimum height=0.80cm},
    gatebox/.style={draw=amberline, rounded corners=2.5pt, fill=softamber, line width=0.95pt, align=center, inner sep=3.0pt, minimum height=0.80cm},
    shipbox/.style={draw=winblue, rounded corners=2.5pt, fill=softblue, line width=0.85pt, align=center, inner sep=3.0pt, minimum height=0.80cm},
    badge/.style={fill=navy, text=white, font=\fontsize{6.2}{6.6}\selectfont\bfseries\sffamily, rounded corners=1.2pt, inner xsep=3pt, inner ysep=1.1pt},
    gbadge/.style={fill=amberline, text=white, font=\fontsize{6.2}{6.6}\selectfont\bfseries\sffamily, rounded corners=1.2pt, inner xsep=3pt, inner ysep=1.1pt},
    sbadge/.style={fill=winblue, text=white, font=\fontsize{6.2}{6.6}\selectfont\bfseries\sffamily, rounded corners=1.2pt, inner xsep=3pt, inner ysep=1.1pt},
    lbl/.style={font=\fontsize{6.6}{7.2}\selectfont\sffamily, text=slate!95!black, inner sep=1.5pt}
]
\node[stepbox, text width=2.55cm] (ing) at (0,0) {\vspace{1.5pt}\textbf{PDF Parsing}\\Symbols repaired;\\1,000-char chunks};
\node[badge] at (ing.north) {1};

\node[stepbox, text width=2.82cm, right=0.36cm of ing] (ret) {\vspace{1.5pt}\textbf{Hybrid Search}\\Keyword + semantic;\\top 40 re-ranked};
\node[badge] at (ret.north) {2};

\node[shipbox, text width=3.45cm, right=0.36cm of ret] (cor) {\vspace{1.5pt}\textbf{Focus Gate}\\Trust a named paper only\\if the search confirms it};
\node[sbadge] at (cor.north) {3};

\node[shipbox, text width=3.40cm, right=3.20cm of cor] (ctx) {\vspace{1.5pt}\textbf{Page-Ordered Context}\\Grouped by paper, in\\page order, 8,500 tokens};
\node[sbadge] at (ctx.north) {4};

\node[shipbox, text width=3.10cm, right=0.36cm of ctx] (llm) {\vspace{1.5pt}\textbf{Answer}\\\texttt{Olmo-3.1-32B} +\\2-sentence starter prompt};
\node[sbadge] at (llm.north) {5};

\draw[->, line width=0.8pt, navy!85] (ing) -- (ret);
\draw[->, line width=0.8pt, navy!85] (ret) -- (cor);
\draw[->, line width=0.9pt, winblue] ([yshift=6pt]cor.east) -- node[above, lbl, text=winblue!95!black]{\textbf{Confirmed:} 55\% of context} ([yshift=6pt]ctx.west);
\draw[->, line width=0.75pt, slate!85] ([yshift=-6pt]cor.east) -- node[below, lbl]{\textbf{Not confirmed:} best chunks} ([yshift=-6pt]ctx.west);
\draw[->, line width=0.85pt, winblue] (ctx) -- (llm);

\end{tikzpicture}%
}
\vspace{-0.30cm}
\caption{The submitted top-20 system (573.6~MB unpacked). Blue: the three choices that reduce confusion (Section~\ref{sec:system}).}
\label{fig:pipeline}
\vspace{-0.34cm}
\end{figure*}

\section{The Submitted System}\label{sec:system}
\subsection{Retrieval With a Corroborated Focus Gate}
Figure~\ref{fig:pipeline} shows the submitted system. First, the parser repairs symbol fonts in some journal PDFs whose text layer holds the wrong characters, so that a printed 3~$\mu$Sv/h is no longer read as 3~mSv/h, 1,000 times larger. It then splits each PDF into 1,000-character chunks. BM25~\cite{bm25} (a keyword search) and a dense model, \texttt{bge-base-en-v1.5}~\cite{bge} (a semantic search), each return their top 60 chunks. Reciprocal rank fusion~\cite{rrf} merges the two lists. A cross-encoder, \texttt{ms-marco-MiniLM-L-12-v2}~\cite{minilm}, then scores the top 40 chunks again.

Many questions name or describe a specific paper, so the system also decides which paper a question is about. A detector looks for paper titles and rare identifiers in the question and boosts the matching papers. A name match alone is not enough. In an audit on 604 PDFs, name matching found the right paper on 54 of 57 AI questions. But on 31 of 43 DONES questions, it focused only on wrong papers, because DONES papers share plant names such as \emph{Test Cell} and \emph{HFTM}. A named paper therefore gets up to 55\% of the 8,500-token context only if one of its chunks also ranks in the top 30 search results. Without a confirmed name, a paper gets this focus only if it clearly leads the results. In all other cases, chunks fill the context by rank. Lastly, the system groups the chunks by paper and puts them in page order, so the model reads each paper in its original sequence. It paces itself at 60~s per question, with a short fallback context near the time limit.

\subsection{Less Instruction, Better Reading}
Our first strong prompt, the commit-style prompt of submission \#5, started the answer with \texttt{"Reasoning:"} and added rules against refusals and false premises. It produced long, hesitant drafts and extra calls to rescue them (58.57 in 2,153~s). The starter kit of the challenge~\cite{starterkit} and an open baseline by \texttt{kirkju} used a two-sentence prompt, so we tried it, removing the prefill, the rules and the rescue calls together. The public score rose to 61.90 with the plain prompt on DONES questions only, and to \textbf{64.76} (1,961~s) with it on all questions.

The organizers do not publish the domain split of the 50 public questions. A probe submission that answered only the questions our classifier labeled as DONES ran as long as 15 answers, not 35, so the public set has 15 DONES and 35 AI questions. The two public gains were thus one more DONES question (3.33 points), then two more AI questions (1.43 each).

\section{Testing Protocol}
Three problems distorted our early tests, and we fixed each. Our first practice questions were too easy, so later tests used the organizers' samples and harder practice questions over a 604-PDF corpus. Prompts changed across GPU sessions, so the best system and the candidate now run on the same GPU, usually in one process. OLMo judged its own answers: on the 25 sample questions, it preferred an evidence-heavy configuration over the baseline (88.3 vs.\ 75.0), while blind grading by Claude preferred the baseline (68.3 vs.\ 60.0). Answers now go into a \emph{blind packet} (system names hidden), which DeepSeek V4.1 Flash (version 1017, high reasoning effort) grades twice ($\kappa = 0.88$--$0.98$ on three test sets).

Even so, the same answer sometimes gets a different verdict when graded again, which we call \emph{grader noise}. To limit its effect, we count a \emph{strict} pass only when both passes accept an answer, and a \emph{clean} flip only when both passes agree on whether the question was fixed or broken. Submission \#11 tied our best score at 64.76, although local tests showed gains of $+5/{-}2$ and $+6/{-}1$, so we checked all 16 grading packets. In 93 of 2,100 comparisons of the same answer text across packets (4.4\%), the strict verdict changed. This noise hides small gains. We compare two systems question by question with an exact sign test~\cite{dixon1946}, the standard paired test for CI algorithms~\cite{derrac2011}. At a 4.4\% flip rate and assuming independent flips, it detects a real gain 80\% of the time only if the gain is about 20 percentage points on our 49-question DONES set, or 12 on our 89-question set~\cite{card2020}. Our local gains were smaller (Table~\ref{tab:results}), and the 50-question public test cannot settle them either. We therefore tested whether the assumption behind each method holds and, for deciders, computed the largest gain they could give (Table~\ref{tab:results}). We kept a change to the system only if it made the system simpler and did not lower the public score, as with the plain prompt.

\begin{table*}[!t]
\caption{Tested Methods and Results Against the Baseline ($p$: Two-Sided Sign Test; Public: 50-Question Test)}
\label{tab:results}
\centering
\scriptsize
\setlength{\tabcolsep}{3.4pt}
\setlength{\aboverulesep}{0pt}
\setlength{\belowrulesep}{0pt}
\renewcommand{\arraystretch}{1.05}
\begin{tabular}{@{}L{2.50cm}L{2.55cm}L{3.65cm}L{4.45cm}L{3.80cm}@{}}
\toprule
\rowcolor{navy!9}
\rule{0pt}{2.3ex}\textbf{\color{navy}Method} & \textbf{\color{navy}Assumption} & \textbf{\color{navy}Check} & \textbf{\color{navy}Result} & \textbf{\color{navy}Lesson} \\
\midrule
\rowcolor{softblue!75}
\rule{0pt}{2.2ex}\textbf{Plain starter prompt} (II-B) & Fewer rules let the model read the evidence & None possible & DONES 25$\to$29/49 ($+5/{-}1$, $p{=}0.22$); AI 19$\to$22/35 ($+4/{-}1$, $p{=}0.38$) & Simpler and faster; public $+1$, then $+2$ answers \\
\midrule
\textbf{Answer passage added} (IV-A) & The answer passage is missing & Right paper already in context: 22/23 logged & With search results 6$\to$12/24 ($+6/{-}0$, $p{=}0.031$); alone 12/24 ($+8/{-}2$) & 9 of 18 stayed wrong in both setups \\
\addlinespace[1.4pt]
\textbf{Window repacking} (IV-A) & Windowed layers miss early evidence & Answer sentence in last 3,600 tokens: DONES 20$\to$57/85, AI 20$\to$55/62 & 104 questions: 61.1\%$\to$56.1\% ($+2/{-}6$ clean, $p{=}0.289$) & Test accuracy, not position \\
\addlinespace[1.4pt]
\textbf{Fuzzy OWA; council (medoid, T--S)} (IV-B) & Members disagree; the decider is stable & 18/97 mixed; perfect decider $+8/{-}0$; 57/97 choices flip on reversed order & Council $+5/{-}3$ ($p{=}0.727$, Sonnet 5.5) & An order-stable decider \\
\addlinespace[1.4pt]
\textbf{Self-certainty; 2-additive Choquet} (IV-C) & The model is more confident when right & Perfect decider at most $+5/{-}0$ ($p{=}0.0625$) & Both 34/49 ($+4/{-}1$, $p{=}0.375$); public \#7: 58.57 (tie) & Enough fixable answers; confidence that tracks correctness \\
\addlinespace[1.4pt]
\textbf{Real-coded GA} (IV-D) & Retrieval settings have room to improve & First fitness already 0.96 (max 1) & Train 0.834$\to$0.841; validation 0.844$\to$0.816 (random 0.820) & Headroom and a validation split \\
\addlinespace[1.4pt]
\textbf{Three LoRA adapters} (IV-E) & Corrected answers teach the model to check & Targets ${\sim}62\%$ of length; 22 reject the premise & \texttt{<think>} checks right 1/4; adapter 2: 26$\to$22/56 ($+2/{-}5$ clean); adapter 3: 24$\to$27/56 ($+4/{-}2$ clean), public 64.76 (tie) & Targets mostly in the model's own words \\
\bottomrule
\end{tabular}
\vspace{-0.30cm}
\end{table*}

\section{Evidence Tests and CI Methods}

\subsection{Adding and Moving Evidence}\label{sec:evidence}
Before the CI methods, we tested two direct fixes: adding the passage that contains the answer to the prompt, and moving the best passages next to the question. The first is a deliberate cheat: on 18 DONES questions that our system answered wrongly and 6 controls that it answered correctly, we gave the model the passage that contains the answer (a real system does not know it in advance), either added to the normal search results or as its only context. With the normal search results, the passage fixed 6 of the 18 wrong answers and did not break any controls (strict passes rose from 6/24, the controls alone, to 12/24, $p = 0.031$). As the only context, it fixed 8 but broke 2 controls. Yet 9 of the 18 questions stayed wrong in both setups, with the exact answer passage in front of the model. For half of these questions, better search could not have helped: the model had the evidence and did not use it. Our system (Section~\ref{sec:system}) and the CI methods that follow therefore target how the model uses evidence.

Most of OLMo's layers attend only to the last 4,096 tokens of the prompt, so evidence early in the 8,500-token context can be out of their view~\cite{olmo3}. Window repacking keeps the same retrieved chunks but changes their order. It places the highest-ranked chunks, at most 3,100 tokens of them, at the end of the context, right before the question~\cite{lost}. In a check of the prompts alone, on 85 DONES and 62 AI practice questions with a known answer sentence, repacking moved that sentence into the last 3,600 tokens of the prompt, which end with the question, for 57 instead of 20 DONES questions and 55 instead of 20 AI questions. We then ran the model on 104 of our practice questions. Balanced accuracy fell from 61.1\% to 56.1\%: repacking fixed 2 questions and broke 6 ($p = 0.289$, not significant). In our prompt check, 4 of the 6 broken questions had their answer sentence moved into the window. Putting the answer inside the attention window did not make the model use it.

\subsection{Fuzzy Aggregation}
A model can give a better answer if it answers several times and a decider picks one. We tested this twice. First, the model wrote three answers to each question. Each answer got a support score from its agreement with the other two, combined with Yager's ordered weighted averaging (OWA) operator~\cite{yager1988} under the fuzzy quantifier ``most'', and the best-supported answer won. On the public test, this tied our first submission, which answered each question once, at 57.14, and took $2.2\times$ the time.

Next, we built a council of three \emph{members}. Each member answered the same question with a different context: focused on the most likely paper, that paper read in page order, or the best chunks from all papers. Two deciders chose among the members. Medoid voting picks the answer that agrees most with the other two. It scored 58.57 publicly, the equivalent of one more AI answer, and a later single-answer setup matched it. A zero-order Takagi--Sugeno rule base~\cite{takagi1985} combined a vote by OLMo acting as chairman with three other fuzzy degrees, such as agreement with the other members. It scored 55.71.

To see why the council did not help, we ran it on 97 local questions, and Claude Sonnet 5.5 graded every member answer. The members rarely disagreed: on 79 of the 97 questions, all three were right or all three were wrong. A perfect decider, which always picks a correct member when one exists, could still fix 8 answers on the other 18 questions, enough for a significant gain ($p = 0.0078$). The council fixed 5 of them and broke 3 correct answers ($p = 0.727$). When we gave the chairman the same three answers in reverse order, its choice changed on 57 of the 97 questions. As in Section~\ref{sec:evidence}, changing the context often did not change whether the model answered correctly. The decider failed because its choice depended on the order of the answers (Table~\ref{tab:results}).

\subsection{Uncertainty Selection and the Choquet Integral}
Another way to choose between answers is to trust the one the model is more confident in, assuming that the model is more confident when it is right. We answered each DONES question twice, once with the commit-style prompt and once with a second prompt that added DONES-specific answer rules, and kept the answer with the higher self-certainty~\cite{kang2025sc}. Self-certainty measures how far the model's next-token distribution is from uniform, averaged over the answer tokens. On 49 DONES practice questions, without distractor PDFs, the commit-style prompt passed 31, and at least one of the two answers passed on 36. A perfect decider could therefore fix at most 5 questions, too few for significance ($p = 0.0625$ even with no losses). Self-certainty fixed 4 and broke 1 (34/49, $p = 0.375$). To combine more signals, we fitted a 2-additive Choquet integral~\cite{grabisch1997}, a weighted sum that also gives weights to pairs of signals, with monotonicity constraints and leave-one-out validation. Its four normalized signals $z \in [0,1]^4$ are the self-certainty (sc), mean log-probability, low entropy and worst-token stability of the answer:
\begin{equation}
C_m(z) = \sum_{i=1}^{4} m_i z_i + \sum_{1 \le i < j \le 4} m_{ij}\min(z_i, z_j).
\label{eq:choquet}
\end{equation}
The integral gave self-certainty 76\% of the weight (Shapley value $\phi_{\text{sc}} = 0.7554$), so it mostly reproduced self-certainty and also reached 34/49. On the public test, submission \#7 used self-certainty selection on DONES questions and tied our earlier score at 58.57.

Confidence also rewards wrong evidence: when a shorter 4,500-token context pulled in an outdated 2018 paper, the model copied its numbers and was more certain than with the correct answer (20.84 vs.\ 19.37).

\subsection{Evolutionary Search}
Our retrieval settings were chosen by hand, so we tested whether evolutionary search could find better ones. A real-coded genetic algorithm~\cite{poyatos2024gpais} (population 30, 30 generations, BLX-0.3 crossover, 862 evaluations) tuned 18 retrieval settings on 103 practice questions, with 51 held out for validation. The first fitness, whether the answer sentence reached the context, already scored 0.96 of 1 with hand-set settings, so a second fitness also rewarded ranking it high. Its best settings improved on training ($0.834 \to 0.841$) but fell on validation ($0.844 \to 0.816$), below a random search with the same budget (0.820), because 18 settings overfitted about 100 questions. Our retrieval had little room left, which agrees with Section~\ref{sec:evidence}: most errors happen after the evidence reaches the model.

\subsection{Weight Adaptation and Instruction}
If the model does not use evidence that it already has, training might teach it to. We trained three LoRA~\cite{lora} adapters on corrected answers, hoping OLMo would learn to check the premise, the value and its condition. The first learned to write a short \texttt{<think>} check before the plain model answered, but on 16 test prompts its premise and calculation checks were right on only 1 of 4 each.

The second adapter learned from 349 DONES examples, mostly from about 275 practice questions that Claude Opus 5.5 wrote from our local papers. Claude corrected OLMo's 93 wrong answers, shortening them to about 62\% of their length. On 56 held-out DONES questions, strict passes fell from 26 to 22 ($+2/{-}5$ clean). The adapter learned to say less: its answers were about 15\% shorter, and most breaks dropped a part such as a final calculation. Because 22 training answers began by rejecting the premise, it also called the premise wrong on 3 normal questions and missed all 4 real false premises.

The third adapter trained mostly on OLMo's own passing answers (173 of 188 targets, 15 corrections), with no premise openers and half the learning rate, so answer length stayed at $0.98\times$. In a new packet, it rose from 24 to 27 ($+4/{-}2$ clean, $p = 0.69$, not significant). It tied our best public score (64.76) but ran slower, so we kept the plain system. Training changed the form of the answers, such as their length and opening phrase, and did not teach the model to check its evidence.

We also tested more instruction, the opposite of our plain prompt. Stricter answer rules fixed 1 and broke 10 DONES questions that were not used to write them, and a two-pass method that first extracted facts scored 61.43 publicly ($-3.33$).

\section{Conclusion}
\emph{Evidence in view is not evidence used.} In this challenge, most wrong answers did not come from failed search. Answers often stayed wrong even with the exact answer passage in the prompt, and the answer sentence already reached the context for nearly every question. Our best system (64.76, top 20) therefore reduced what could confuse the model instead of adding steps.

The CI methods failed for reasons that we could measure, and each reason gives a lesson (Table~\ref{tab:results}). With a grader that flips 4.4\% of verdicts, a method's assumption and its best possible gain should be measured before the method is trusted.

For systems that answer from documents, our results suggest one habit: for each value in the answer, state the paper it came from and the condition it applies to. In the vacuum-stand example, the 1~kHz measurement was real, but the system gave it to the wrong paper.

\textbf{Limits.} Most practice questions were written by Gemini 4 Carbon and Claude Opus 5.5 from our local papers and can be easier than the hidden ones, and we never saw which public answers the judge marked correct. The adapter tests were small (16 and 56 questions), and the 56 include the 12 DONES questions of a 24-question sealed split, which we reused to compare checkpoints.

\section*{Acknowledgments}
We thank the IEEE CIS challenge organizers. Following IEEE policy, we disclose that LLMs wrote most of our practice questions, graded our local tests, and assisted with code, statistical analysis and editing. The authors checked all code, runs and claims.

\end{document}